\documentclass[conference]{IEEEtran}
\usepackage[T1]{fontenc}
\usepackage[utf8]{inputenc}
\usepackage{amsmath,graphicx,booktabs,multirow,xcolor,microtype,tikz,enumitem,cite}
\usepackage{etoolbox}
\usepackage[most]{tcolorbox}
\usepackage[font=footnotesize]{caption}
\usepackage[hidelinks]{hyperref}
\usetikzlibrary{arrows.meta,positioning,calc}
\definecolor{tbblue}{HTML}{257DE0}\definecolor{tborange}{HTML}{F47230}\definecolor{tbgreen}{HTML}{00B894}\definecolor{tbgray}{HTML}{8A8A8A}
\newcommand{\method}{ThinkBackVLA}
\newcommand{\goto}{\textsc{Go there}}\newcommand{\say}{\textsc{Say it}}
\newcommand{\takeaway}[1]{\smallskip\noindent\textbf{Takeaway.} \textit{#1}}
\newtcolorbox{summarybox}{colback=tbblue!5,colframe=tbblue!70,boxrule=.6pt,arc=2pt,left=5pt,right=5pt,top=4pt,bottom=4pt,fontupper=\small}
\setlist{nosep,leftmargin=*}

\title{\LARGE \method{}: Reason What Broke, Return to the Familiar\\ for Retraining-Free Adaptation to Compound Mid-Task Changes}
\author{\IEEEauthorblockN{Tsung-Lung Yang}\IEEEauthorblockA{National University, San Diego, CA, USA\\ webureetaipei@gmail.com}}

\newsavebox{\overviewbox}
\makeatletter\apptocmd{\@maketitle}{\begin{center}\usebox{\overviewbox}\end{center}\vspace{-1mm}\noindent\begin{minipage}{\textwidth}\setcounter{figure}{0}\captionof{figure}{\overviewcaption}\end{minipage}\vspace{4mm}\par}{}{\errmessage{title patch failed}}\makeatother
\newcommand{\overviewcaption}{\textbf{\method{} in one picture.} The bottle the robot was reaching for is gone and the basket has moved. An object tracker and a reasoning model find which pieces of the plan broke, and only those are repaired. The robot policy is then shown the scene as it knows it, and its moves are carried back to the real places. Neither model is retrained.}
\begin{document}
\begin{lrbox}{\overviewbox}\footnotesize
\begin{tikzpicture}[font=\footnotesize,>={Stealth[length=5pt]},
 box/.style={draw=black!45,rounded corners=2pt,align=center,inner sep=4pt,fill=white,minimum height=25mm},
 hd/.style={font=\footnotesize\bfseries,text=black!75}]
\node[box,draw=tborange,fill=tborange!8,minimum width=27mm] (w) {\textbf{World changes}\\[2pt]\scriptsize BBQ sauce: \textcolor{red!75!black}{gone}\\\scriptsize basket: \textcolor{red!75!black}{moved 20\,cm}\\\scriptsize while the arm is\\\scriptsize already reaching};
\node[box,draw=tbgreen,fill=tbgreen!8,right=7mm of w,minimum width=33mm] (r) {\begin{tabular}{@{}l@{\ \ }l@{}}\textbf{WHAT} to take & \textcolor{red!75!black}{broken}\\\textbf{FROM} where & follows WHAT\\\textbf{HOW} to grasp & works\\\textbf{TO} where & \textcolor{red!75!black}{broken}\end{tabular}};
\node[box,draw=tbgreen,fill=tbgreen!8,right=7mm of r,minimum width=29mm] (f) {\scriptsize What was it for?\\\scriptsize ``a dip for fries''\\[2pt]WHAT $\rightarrow$ \textbf{ketchup}\\TO $\rightarrow$ \textbf{new place}\\[2pt]\scriptsize keep the rest};
\node[box,draw=tbblue,fill=tbblue!9,right=7mm of f,minimum width=31mm] (v) {\textbf{Familiar view}\\[2pt]\scriptsize ketchup is shown as the\\\scriptsize BBQ sauce, at its old place;\\\scriptsize the basket is shown\\\scriptsize where it used to be};
\node[box,fill=black!6,right=7mm of v,minimum width=25mm] (p) {\textbf{Frozen VLA}\\[2pt]\scriptsize acts as usual;\\\scriptsize moves are carried\\\scriptsize back to the\\\scriptsize real places};
\draw[->] (w)--(r);\draw[->] (r)--(f);\draw[->] (f)--(v);\draw[->] (v)--(p);
\node[hd,above=1mm of w] {Mid-task};\node[hd,above=1mm of r] {1. What broke?};\node[hd,above=1mm of f] {2. Repair only that};\node[hd,above=1mm of v] {3. Return to the familiar};\node[hd,above=1mm of p] {4. Act};
\end{tikzpicture}
\end{lrbox}
\maketitle\setcounter{figure}{1}
\makeatletter\def\@currentlabel{1}\label{fig:overview}\makeatother

\begin{abstract}
A robot is reaching for the BBQ sauce when the bottle disappears and the basket is moved. A reasoning model can work out what to do: take the ketchup, use the new basket position. But can the robot then do it? We find that a correct thought is often not enough, and neither is moving the hand to the right place: a vision-language-action (VLA) policy still fails when the scene looks unfamiliar. \method{} closes this gap without training. It splits a plan into four pieces (what, from where, how, to where), uses tracking and reasoning to find which ones broke, repairs only those, and then shows the frozen policy the scene as it already knows it, while its moves are carried back to the real places. In 111 simulated cases that change while the arm is moving, with Qwen3-VL-4B reasoning and GR00T N1.7 acting, \method{} succeeds in 69\% on average. Telling the policy the same thought in words gives 1\%; moving the hand to the right place first gives 21\%. The lead is 36 points when one piece of the plan breaks and 59 when two break at once. We also report that step-by-step reasoning noticed a missing object in 86 of 86 questions but named a valid replacement in only one, and that our own reasoning steps did not pass a test against a one-sentence hint. Object positions and the familiar views come from the simulator, so the results show what the principle can achieve, not yet a deployable system.
\end{abstract}

\section{Introduction}
You ask a robot for BBQ sauce as a dip for your fries. While its arm is moving, someone takes the bottle away and pushes the basket aside. A person would shrug, take the ketchup, and drop it into the basket at its new place. Robot policies struggle with much less. When the world changes after the robot has started, success drops by 11 to 26 points across 14 recent policies~\cite{liberomax}.

One popular answer is to let robots \emph{reason}: a language model thinks about the scene and tells the robot what to do~\cite{ecot,inner,failsafe}. This paper asks what happens \emph{after} the thought. Suppose the reasoning is right. Can the robot policy carry it out?

\textbf{Our finding: often it cannot.} A \emph{vision-language-action} (VLA) model is a policy that turns camera images and an instruction into arm movements. It learned its skills in certain scenes. Tell it the right answer in words, and it mostly keeps doing what it learned. Even if we move its hand to the right place first, it often fails, because what it sees there is unfamiliar.

\textbf{Our idea: think, then go back to the familiar} (Fig.~\ref{fig:overview}). Imagine a player who has practiced thousands of shots from one spot. The hoop is moved. Telling her where it is now does not give her the practice. But suppose she wore glasses that show the hoop where it always was, and her throw were redirected to the real hoop. She could simply use the skill she has. \method{} builds such glasses for a robot policy, and lets a reasoning model decide what they should show.

\textbf{Why not just collect more data?} A plan has four pieces, so there are already 15 ways in which it can break, multiplied by all objects and places. Nobody can demonstrate them all. Repairing piece by piece needs four repairs, however the changes combine.

\begin{summarybox}
\textbf{The paper in one minute}
\begin{itemize}
\item \textbf{Problem.} The world changes while the robot is acting. Reasoning finds the right answer, but the policy cannot carry it out.
\item \textbf{Method.} Find the broken pieces of the plan, repair only those, and show the policy a scene it already knows.
\item \textbf{Main result.} Same thought, different ways to act on it: said in words 1\%, hand moved there first 21\%, \textbf{\method{} 69\%}.
\item \textbf{Compound changes.} With two broken pieces, moving the hand first falls to 6\%; \method{} keeps 65\%.
\item \textbf{Cost.} No new demonstrations and no retraining.
\end{itemize}
\end{summarybox}

\noindent\textbf{Contributions.}
\begin{enumerate}
\item \textbf{A finding.} For a frozen VLA policy, a right thought and a hand in the right place are often not enough. We show where the task is lost (Sec.~\ref{sec:results},~\ref{sec:why}).
\item \textbf{A method.} \method{} connects reasoning to a frozen policy: reason about what broke, repair only that, return to the familiar (Sec.~\ref{sec:method}).
\item \textbf{A controlled test.} 111 cases with mid-task changes, about half of them compound, where every way of acting receives the \emph{same} thought (Sec.~\ref{sec:setup}).
\item \textbf{Lessons on robot reasoning,} including negative results: noticing is not repairing, and longer reasoning recipes did not clearly beat one good sentence (Sec.~\ref{sec:lessons}).
\end{enumerate}

\begin{table*}[t]
\centering\small
\caption{\textbf{Results at a glance.} The first three rows are about \method{}; the others are useful for anyone who connects reasoning models to robots.}
\label{tab:glance}
\renewcommand{\arraystretch}{1.25}
\begin{tabular}{@{}r@{\hspace{10pt}}p{.46\textwidth}p{.31\textwidth}@{}}
\toprule
\multicolumn{1}{c}{Number} & What it says & Why it matters\\
\midrule
{\large\textbf{\textcolor{tbblue}{69\% vs.\ 21\%}}} & Success of \method{} and of the strongest rival, which moves the hand to the right place first (Fig.~\ref{fig:main}) & Being in the right place is not enough\\
{\large\textbf{\textcolor{tbblue}{53 to 1}}} & Cases that only \method{} solves, against cases that only this rival solves & The gain is not luck\\
{\large\textbf{\textcolor{tbblue}{65\% vs.\ 6\%}}} & The same comparison when two pieces of the plan break at once (Fig.~\ref{fig:why}a) & Compound changes are where it counts\\
\midrule
{\large\textbf{\textcolor{tbblue}{86 vs.\ 1}}} & Of 86 missing-object questions, how many ``think step by step'' noticed, and how many it repaired (Fig.~\ref{fig:think}a) & Noticing is not repairing\\
{\large\textbf{\textcolor{tbblue}{29\% to 71\%}}} & Right replacements without and with the question ``what was it for?'' (Fig.~\ref{fig:think}b) & A cheap addition to any planner prompt\\
{\large\textbf{\textcolor{tbblue}{0\% to 87\%}}} & Success after the target moves, without and with a fixed shift rule and no reasoning at all (Fig.~\ref{fig:shift}) & Reason only where meaning matters\\
\bottomrule
\end{tabular}
\end{table*}

\section{The Problem: A Right Thought Can Still Fail}
\textbf{A plan has four pieces.} For ``put the BBQ sauce in the basket'' they are: \textbf{what} to take, \textbf{from} where, \textbf{how} to grasp it, and \textbf{to} where. A change in the world breaks one or more of them:
\begin{itemize}
\item \textbf{Basket moved:} \emph{to} breaks.
\item \textbf{Target moved and blocked:} \emph{from} and \emph{how} break. The object stands elsewhere, with something tall right beside it, so the usual grasp no longer fits.
\item \textbf{Target missing:} \emph{what} breaks. Another object can do the same job.
\item \textbf{Target missing and basket moved:} \emph{what} and \emph{to} break.
\end{itemize}
We call the second and fourth \emph{compound} changes: two pieces break at once. When \emph{what} breaks, the new object also stands somewhere else; we count this as one broken piece.

\textbf{Three things can go wrong.} The robot may \emph{think} wrongly, its hand may be in the \emph{wrong place}, or it may be in the right place with the right thought and still not know \emph{how to act} there. Better reasoning addresses the first and motion planning the second. This paper is about the third.

\section{\method{}: Reason What Broke, Return to the Familiar}
\label{sec:method}
\begin{figure*}[t]
\centering\includegraphics[width=\textwidth]{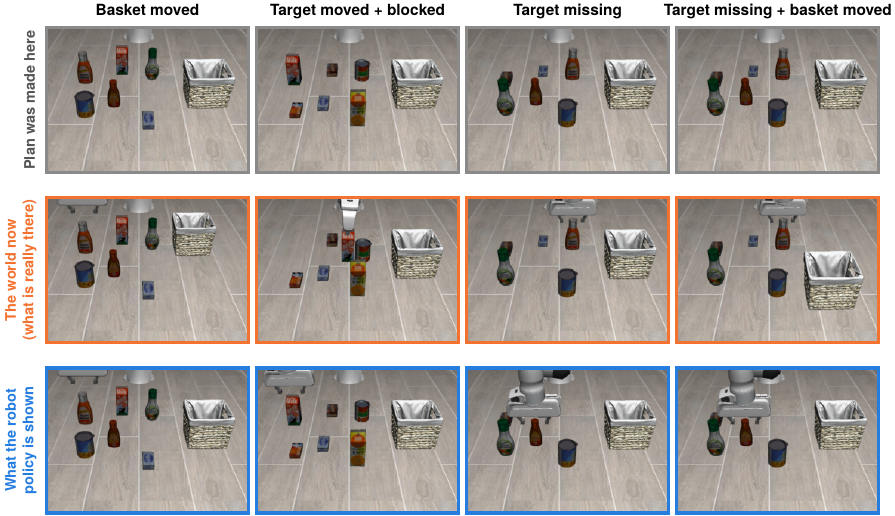}
\caption{\textbf{What the policy is shown.} Top: the scene in which the plan was made. Middle: the real scene after the change. Bottom: the familiar view given to the policy at the same moment. In the two columns on the right, the replacement is shown as the missing object, at its old place. Pictures rendered in our simulator with a scripted hand for illustration.}
\label{fig:scenes}
\end{figure*}
\method{} wraps around a policy. It changes what the policy sees and where its moves are applied, never the policy itself.

\subsection{Step 1: What broke?}
A vision-language model (Qwen3-VL-4B~\cite{qwen3vl}) sees a picture from before the change and one from now, plus short notes from an object tracker, such as ``the basket stands 18\,cm away from its old place''. It goes through the four pieces and says for each one: still works, or broken.

Distances and free space can simply be measured. In the robot experiments the tracker therefore decides on \emph{from}, \emph{how}, and \emph{to}, and the model decides what needs knowledge: \emph{what} to take now.

\subsection{Step 2: Repair only that}
For each broken piece the model asks: \emph{what was this piece for?} Then it picks the most familiar thing that does the same job, and leaves the other pieces alone. The question comes from a classic finding in psychology: people get stuck on the usual use of an object~\cite{duncker}. Asking for the purpose opens the view to replacements.

\subsection{Step 3: Return to the familiar}
This is the heart of the method (Fig.~\ref{fig:scenes}). The hand is first moved to the repaired place. Then, at every query, the policy receives camera images and an arm position \emph{as if nothing had changed}: the target stands at its old place, the basket too, and a replacement looks like the original object.

Technically, this is one change of coordinates. Let $h$ be the place the policy knows, $p$ the real place, and $R_\psi$ a turn of the hand by angle $\psi$ (90$^\circ$ if the usual grasp is blocked, else 0). A real position $x$ is shown to the policy as
\begin{equation}
\tilde{x} = R_\psi^{-1}\,(x-p) + h ,
\end{equation}
and the policy's move $\tilde{a}$ is carried out as $a = R_\psi\,\tilde{a}$. While reaching, $p$ and $h$ are the real and the known place of the target. Once the object is lifted, they become the real and the known place of the basket. If a replacement is taller or shorter than the original, the height is adjusted as well.

\subsection{Step 4: Act, and look again}
The frozen policy acts in the scene it knows. If the object slips or is pushed away, the current position is measured again and the view is rebuilt.

\takeaway{Reasoning decides what the familiar view should show. The policy only ever uses the skill it already has.}

\section{How We Tested It: Same Thought, Different Ways to Act}
\label{sec:setup}
\textbf{Robot policy and tasks.} We use the public GR00T N1.7 checkpoint~\cite{groot,n17} for LIBERO-Object~\cite{libero}, ten simulated tasks of the form ``pick up X and place it in the basket''. Without any change, this policy succeeds in 93\% of 30 episodes.

\textbf{The change comes mid-task.} The arm starts normally. When the hand is 18\,cm from the target, the world changes. The change stays until the end of the episode.

\textbf{111 cases.} There are 29 cases with a moved basket, 24 with a moved and blocked target, 29 with a missing target, and 29 with a missing target and a moved basket. Before any test, a scripted hand solved every case, so all of them can be solved. For missing targets the request states a purpose (``as a dip for potato wedges''), and an object that serves it is in the scene.

\textbf{Five ways to act.} The reasoning model thinks \emph{once} per case. That thought goes to all of them:
\begin{itemize}
\item \textbf{No reasoning:} the policy just goes on.
\item \textbf{\say{}:} the thought becomes a new instruction, e.g.\ ``pick up the ketchup and place it in the basket at the left''.
\item \textbf{\goto{}:} the hand is moved (and turned) to the right place before the grasp, and again before letting go. The policy gets the name of the new object and sees the real scene. This follows the old and effective idea of a coarse approach followed by a learned fine motion~\cite{johns}.
\item \textbf{\method{}:} the same hand moves as \goto{}, plus the familiar view.
\item \textbf{Correct thought given:} \method{} with the right answer handed to it. This is the upper limit.
\end{itemize}
\goto{} is the important rival. It separates ``the hand was in the wrong place'' from ``the scene looked unfamiliar''.

\textbf{Success} means that an object which does the job lies in the real basket. A wrong object does not count.

\textbf{Rules fixed in advance.} Before the run we wrote down what would count as success for the method: at least 20 points above the better of \say{} and \goto{}, and above no reasoning, with each kind of change weighted equally. Averages in this paper use that weighting. Intervals are 95\% bootstrap intervals over cases. Appendix~\ref{app:when} says what was decided when.

\section{Results: The Familiar View Makes the Difference}
\label{sec:results}
\begin{figure*}[t]
\centering\includegraphics[width=\textwidth]{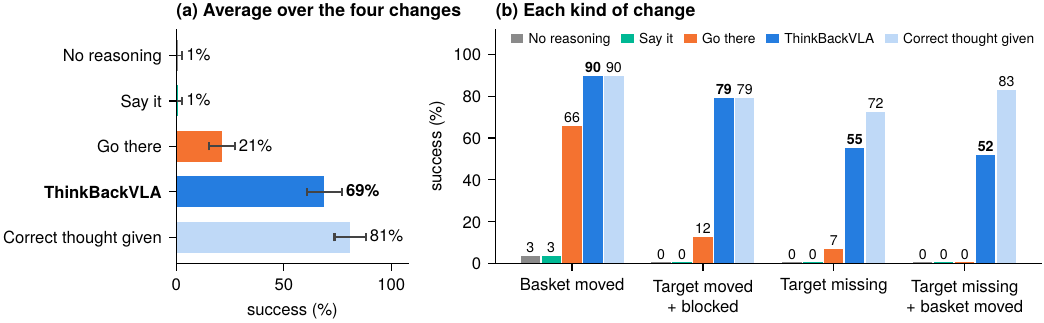}
\caption{\textbf{Same thought, different ways to act on it.} (a) Average over the four kinds of change, with 95\% intervals. (b) Each kind separately (29, 24, 29, and 29 cases). In the first two kinds the target is still there, so \method{} and the upper limit had the same repairs.}
\label{fig:main}
\end{figure*}

\subsection{\method{} succeeds more than three times as often as the best rival}
\method{} reaches 69\% [61, 77], \goto{} 21\% [15, 27], and \say{} 1\% [0, 3] (Fig.~\ref{fig:main}). The lead over \goto{} is \textbf{48 points} [38, 57], against the 20 we had required. It stays clear if we resample whole scenes instead of cases ([41, 53]).

Case by case, 53 cases are solved only by \method{} and 1 only by \goto{} ($p<10^{-14}$, exact sign test). No case is solved only by \say{}.

\subsection{Words hardly move the policy}
\say{} gives the policy exactly the right information, yet succeeds in just 1 of 111 cases, the same one as with no reasoning. This fits reports that VLA policies largely ignore changes in the instruction~\cite{liberoplus,liberopro}. In a smaller pilot with a simpler sentence, words helped a little (2 of 10 cases with a missing target).

\subsection{Being in the right place helps only in the easy case}
When just the basket moves, \goto{} does well (66\%, against 90\% for \method{}). When the grasp is blocked it falls to 12\% (against 79\%), and with a missing target to 7\% and 0\% (against 55\% and 52\%).

\subsection{Most of the remaining gap is thinking, not acting}
With the correct thought given, success is 81\%. The reasoning model chose the wrong object in 18 of the 58 cases with a missing target, and all 18 failed. In the 93 cases with a right thought, \method{} succeeds in 82\%.

\takeaway{With identical thoughts and identical hand moves, showing the policy a familiar scene raises success from 21\% to 69\%.}

\section{Why It Works: Where the Task Is Lost}
\label{sec:why}
\begin{figure*}[t]
\centering\includegraphics[width=\textwidth]{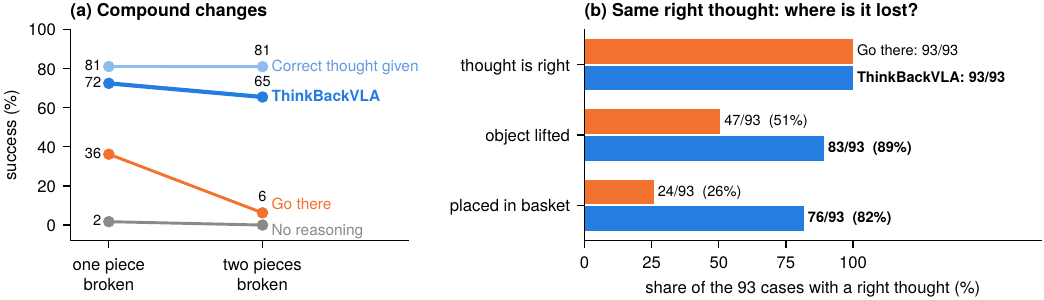}
\caption{\textbf{Where success is lost.} (a) From one broken piece (basket moved; target missing) to two (moved and blocked; missing and basket moved). (b) Only the 93 cases with a right thought: how many objects were lifted, and how many ended up in the basket.}
\label{fig:why}
\end{figure*}

\subsection{Compound changes hurt the rival far more}
With one broken piece, \method{} leads \goto{} by 36 points (72\% against 36\%). With two, it leads by 59 (65\% against 6\%; Fig.~\ref{fig:why}a). The upper limit does not drop at all (81\% both times). This is what one would hope for from repairing piece by piece. Two cautions apply. The one-piece and two-piece cases are different kinds of change, not the same change made harder. And the growth of the lead, 23 points [4, 41], is no longer certain when whole scenes are resampled ([$-1$, 44]).

\subsection{The familiar view helps twice}
Fig.~\ref{fig:why}b follows the 93 cases in which the thought was right. \goto{} lifts the object in 47 of them, \method{} in 83. Of the lifted objects, \goto{} then brings 24 of 47 into the basket, \method{} 76 of 83. So the unfamiliar scene costs the policy about half of the cases at the grasp, and half of the rest on the way to the basket, although its hand had been brought to the right place both times.

\subsection{The lead is not due to a few scenes}
\begin{figure}[t]
\centering\includegraphics[width=\columnwidth]{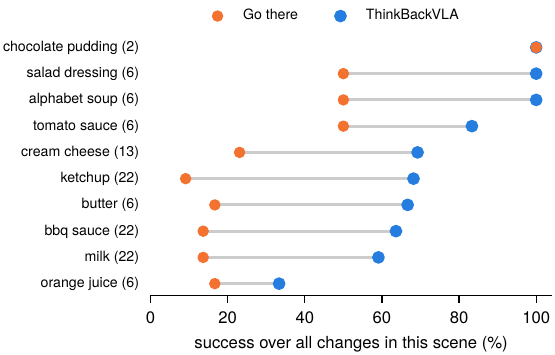}
\caption{\textbf{Every scene,} named after its original target, with the number of cases.}
\label{fig:each}
\end{figure}

\method{} is ahead in nine of the ten scenes and level in the tenth (Fig.~\ref{fig:each}).

\takeaway{The policy has the skill. What it lacks is a scene in which it recognizes when to use it.}

\section{Five Lessons for Reasoning Robots}
\label{sec:lessons}
These come from separate tests of the reasoning model alone, and from pilots. They are useful beyond our method.
\begin{figure*}[t]
\centering\includegraphics[width=\textwidth]{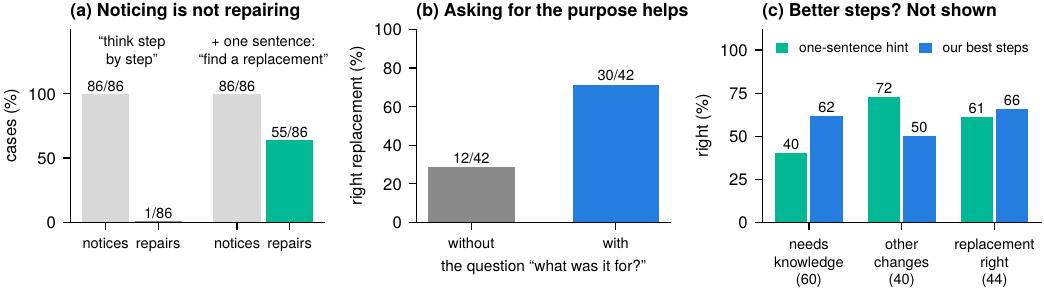}
\caption{\textbf{What we learned about the reasoning step} (Qwen3-VL-4B, no robot). (a) 86 questions with a missing object: how often the model says that \emph{what} is broken, and how often it names a valid replacement. (b) The same recipe without and with the purpose question, 42 questions. (c) Second test: our best recipe against the hint; ``right'' means all broken pieces and the object are correct.}
\label{fig:think}
\end{figure*}

\subsection{Noticing is not repairing}
We asked the model 86 questions in which the wanted object was gone. With ``think step by step'' it noticed this \emph{every} time (the tracker notes say so), but named a valid replacement only \emph{once} (Fig.~\ref{fig:think}a). One added sentence, ``if the wanted thing is not there, choose another thing that is there as a replacement'', raised this to 55 of 86. Systems that only test whether a robot detects a problem will miss this gap.

\subsection{Ask what it was for}
Removing the purpose question from our recipe cut right replacements from 30 to 12 of 42 (Fig.~\ref{fig:think}b). It costs one line in a prompt.

\subsection{More elaborate thinking steps did not clearly win}
We tried eight recipes and expected to show that ours reason better. They did not pass the bar we had set. In the second test our best recipe was 22 points better where knowledge is needed, but 22 points \emph{worse} on the other changes, and almost level with the hint on finding replacements (29 against 27 of 44; Fig.~\ref{fig:think}c). We therefore do not claim better reasoning. The gain in this paper comes from what happens after the thought.

\subsection{Do not reason about what you can measure}
\begin{figure}[t]
\centering\includegraphics[width=\columnwidth]{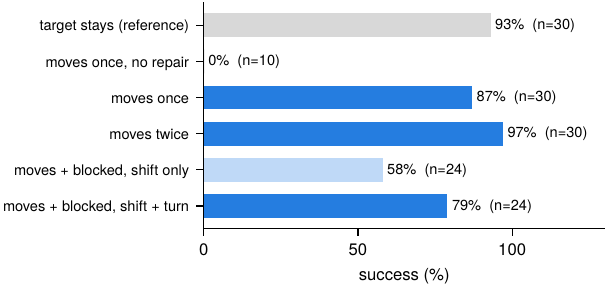}
\caption{\textbf{When the target only moves, a fixed rule is enough.} Pilot without any reasoning: the familiar view is built from the tracked position.}
\label{fig:shift}
\end{figure}
When the target merely moves, a fixed rule that shifts the view brings success from 0\% to 87\%, and to 97\% when it moves twice (Fig.~\ref{fig:shift}). No reasoning is involved. In our tests the model also misjudged measured facts: it called a place intact although the notes said that the object stood 35\,cm away. Leave geometry to the tracker and meaning to the model.

\subsection{If you can train for a change, training may win}
In a small toy world without images, where we trained small models ourselves, turning the view and thinking again raised success on unseen combinations from 45\% to 79\%. But a model trained on randomly turned scenes reached 97\%. Returning to the familiar is most valuable where such training is not possible: a frozen policy, or changes that nobody can list in advance.

\section{Related Work: What Is New Here}
\label{sec:related}
\begin{table}[t]
\centering\footnotesize
\caption{Closest work. A dash means that we found no such test in the parts of the paper we read.}
\label{tab:related}
\setlength{\tabcolsep}{3pt}
\begin{tabular}{@{}lcccc@{}}
\toprule
 & frozen & change during & replaces a & blocked\\
 & VLA & execution & missing object & grasp\\
\midrule
ASPECT~\cite{aspect} & RL agents & -- & similar objects & --\\
CoRe~\cite{core} & yes & yes & -- & --\\
ProAct-VLM~\cite{proact} & no VLA & yes & -- & --\\
Re-Frame~\cite{reframe} & yes & untested & -- & --\\
\textbf{\method{}} & \textbf{yes} & \textbf{yes} & \textbf{yes} & \textbf{yes}\\
\bottomrule
\end{tabular}
\end{table}
\textbf{Returning to the familiar.} Presenting a new situation as a known one is not our invention. \emph{Re-Frame}~\cite{reframe} is the closest work: it maps images and robot state of a frozen VLA into the frame it was trained in, maps the actions back, and switches from object to target during transport. We share this principle for moved objects and claim no novelty there. Re-Frame receives position offsets from a planner, focuses on shifts, and states that perturbations during execution are untested. It also goes further than we do in one respect: it builds its views from camera images, and uses simulator renderings like ours only as an upper bound. \emph{CoRe}~\cite{core} imagines how the policy would continue from a recent good state and has the robot rearrange the scene to rejoin it. \emph{ASPECT}~\cite{aspect} lets a language model describe a new object as a known one, for small reinforcement-learning agents.

What we add is the link to reasoning: tracking and reasoning decide \emph{which} piece of the plan broke and what can take its place, and one mechanism then handles missing objects, blocked grasps, moved baskets, and pairs of them, while the arm is moving. We also isolate the effect of the familiar view: every rival gets the same thought, and the strongest one also the same hand moves.

\textbf{Reasoning for robots.} Many systems let a model think before acting~\cite{ecot}, use feedback to replan~\cite{inner,proact}, or explain and correct failures~\cite{failsafe}. They mostly aim at better thoughts. We ask whether a frozen policy can use them.

\textbf{Benchmarks for change.} LIBERO-MAX changes the world during an episode~\cite{liberomax}. LIBERO-PRO, LIBERO-Plus, and VLA-GAUGE vary scenes, words, and combinations of factors~\cite{liberopro,liberoplus,gauge}, and other work changes the instruction midway~\cite{talk}. They show that policies break. We study how to repair the plan.

\section{Limitations: Simulation, Perfect Tracking, One Policy}
\begin{itemize}
\item \textbf{Ideal views and positions.} Object positions come from the simulator, and it also renders the familiar views. A real robot would need a tracker and image editing or synthesis. Our numbers show what the principle can reach under ideal perception.
\item \textbf{No direct comparison with Re-Frame or CoRe.} For moved objects we would expect Re-Frame with ideal views to behave much like ours.
\item \textbf{The familiar view is a package.} It changes the images, the arm position the policy reads, and the instruction (which keeps the original object name). We did not test these parts separately.
\item \textbf{The world waits.} Thoughts were computed beforehand, about 20 seconds each on a laptop GPU, and the scene stays still after its one change. This is adaptation to sudden changes, not real-time reaction to moving objects.
\item \textbf{Two broken pieces at most.} Three and four are untested.
\item \textbf{Narrow tasks.} One policy, one reasoning model, one task family, one run per case. The cases with a missing target come from four scenes and three pairs of interchangeable objects, and the request states the purpose.
\end{itemize}

\section{Conclusion}
When the world changes, a robot needs more than the right thought. In our tests, neither telling a frozen policy what to do nor bringing its hand to the right place was enough. What helped was to find the broken piece of the plan, repair only that, and let the policy work in a scene it already knows. As reasoning models get better, this last step, from a right thought to a familiar situation, may be what decides whether robots can use them.

\section*{Acknowledgment}
An AI assistant (Claude, Anthropic) was used to write experiment and analysis code, to search and summarize related work, and to draft the text of this paper. The author takes full responsibility for the content.

\bibliographystyle{IEEEtran}
\bibliography{refs}

% Generated by IEEEtran.bst, version: 1.14 (2015/08/26)
\begin{thebibliography}{10}
\providecommand{\url}[1]{#1}
\csname url@samestyle\endcsname
\providecommand{\newblock}{\relax}
\providecommand{\bibinfo}[2]{#2}
\providecommand{\BIBentrySTDinterwordspacing}{\spaceskip=0pt\relax}
\providecommand{\BIBentryALTinterwordstretchfactor}{4}
\providecommand{\BIBentryALTinterwordspacing}{\spaceskip=\fontdimen2\font plus
\BIBentryALTinterwordstretchfactor\fontdimen3\font minus
  \fontdimen4\font\relax}
\providecommand{\BIBforeignlanguage}[2]{{%
\expandafter\ifx\csname l@#1\endcsname\relax
\typeout{** WARNING: IEEEtran.bst: No hyphenation pattern has been}%
\typeout{** loaded for the language `#1'. Using the pattern for}%
\typeout{** the default language instead.}%
\else
\language=\csname l@#1\endcsname
\fi
#2}}
\providecommand{\BIBdecl}{\relax}
\BIBdecl

\bibitem{liberomax}
Y.~Zhang, Z.~Jin, J.~Wang, X.~Zhang, Y.~Zhang, Y.~Liu, Z.~Zhang, D.~Zhang,
  S.~Niu, I.~Lourentzou, J.~Hamm, W.~Ye, and M.~Pavone, ``{LIBERO-MAX}: Do
  robot policies adapt when the world changes?'' \emph{arXiv preprint
  arXiv:2609.36518}, 2026.

\bibitem{ecot}
M.~Zawalski, W.~Chen, K.~Pertsch, O.~Mees, C.~Finn, and S.~Levine, ``Robotic
  control via embodied chain-of-thought reasoning,'' in \emph{Conference on
  Robot Learning (CoRL)}, 2024.

\bibitem{inner}
W.~Huang, F.~Xia, T.~Xiao, H.~Chan, J.~Liang, P.~Florence \emph{et~al.},
  ``Inner monologue: Embodied reasoning through planning with language
  models,'' in \emph{Conference on Robot Learning (CoRL)}, 2022.

\bibitem{failsafe}
Z.~Lin, J.~Duan, H.~Fang, D.~Fox, R.~Krishna, C.~Tan, and B.~Wen, ``{FailSafe}:
  Reasoning and recovery from failures in vision-language-action models,''
  \emph{arXiv preprint arXiv:2510.01642}, 2025.

\bibitem{qwen3vl}
S.~Bai, Y.~Cai, R.~Chen, K.~Chen, X.~Chen, Z.~Cheng \emph{et~al.}, ``{Qwen3-VL}
  technical report,'' \emph{arXiv preprint arXiv:2511.21631}, 2025.

\bibitem{duncker}
K.~Duncker, ``On problem-solving,'' \emph{Psychological Monographs}, vol.~58,
  no.~5, pp. 1--113, 1945.

\bibitem{groot}
{NVIDIA}, J.~Bjorck, F.~Casta{\~n}eda, N.~Cherniadev, X.~Da, R.~Ding
  \emph{et~al.}, ``{GR00T N1}: An open foundation model for generalist humanoid
  robots,'' \emph{arXiv preprint arXiv:2503.14734}, 2025.

\bibitem{n17}
{NVIDIA}, ``{Isaac GR00T N1.7},'' \url{https://github.com/NVIDIA/Isaac-GR00T},
  2026.

\bibitem{libero}
B.~Liu, Y.~Zhu, C.~Gao, Y.~Feng, Q.~Liu, Y.~Zhu, and P.~Stone, ``{LIBERO}:
  Benchmarking knowledge transfer for lifelong robot learning,'' in
  \emph{Advances in Neural Information Processing Systems, Datasets and
  Benchmarks Track}, 2023.

\bibitem{johns}
E.~Johns, ``Coarse-to-fine imitation learning: Robot manipulation from a single
  demonstration,'' in \emph{IEEE International Conference on Robotics and
  Automation (ICRA)}, 2021.

\bibitem{liberoplus}
S.~Fei, S.~Wang, J.~Shi, Z.~Dai, J.~Cai, P.~Qian \emph{et~al.},
  ``{LIBERO-Plus}: In-depth robustness analysis of vision-language-action
  models,'' \emph{arXiv preprint arXiv:2510.13626}, 2025.

\bibitem{liberopro}
X.~Zhou, Y.~Xu, G.~Tie, Y.~Chen, G.~Zhang, D.~Chu, P.~Zhou, and L.~Sun,
  ``{LIBERO-PRO}: Towards robust and fair evaluation of vision-language-action
  models beyond memorization,'' \emph{arXiv preprint arXiv:2510.03827}, 2025.

\bibitem{aspect}
A.~S. Palattuparambil, T.~G. Karimpanal, and S.~Rana, ``{ASPECT}: Analogical
  semantic policy execution via language conditioned transfer,'' \emph{arXiv
  preprint arXiv:2604.08355}, 2026.

\bibitem{core}
Y.~Zhang, D.~Liu, K.~Ye, C.~Song, X.~Li, M.~Hariri, V.~Singh, Y.~Yin, and
  V.~Chaudhary, ``Imagining recovery: Inference-time counterfactual realignment
  for vision-language-action models,'' \emph{arXiv preprint arXiv:2608.14822},
  2026.

\bibitem{proact}
A.~N. Ahmed, O.~Moured, M.~I.~M. Abdul, M.~U. Din, and I.~Hussain,
  ``{ProAct-VLM}: Pre-failure vision-language task replanning with continuous
  perception feedback,'' \emph{arXiv preprint arXiv:2609.37681}, 2026.

\bibitem{reframe}
W.~Hu and Z.~Zeng, ``Don't retrain, re-frame: Kinematic re-anchoring as a
  geometric interface for spatial generalization of frozen {VLAs},''
  \emph{arXiv preprint arXiv:2612.22954}, 2026.

\bibitem{gauge}
J.~Xiao, R.~Ye, D.~Cao, J.~Gu, Y.~Wang, and Z.~Zhu, ``{VLA-GAUGE}:
  Systematically evaluating generalization and robustness in
  vision-language-action models,'' \emph{arXiv preprint arXiv:2610.16567},
  2026.

\bibitem{talk}
G.~Fan, Y.~Wang, Y.~Su, T.~Zhang, S.~Ma, M.~Lin, P.~Zou, and Y.~Tang, ``Speak,
  plan, switch: A benchmark and interactive agent harness for acting on
  evolving user intent,'' \emph{arXiv preprint arXiv:2612.37610}, 2026.

\end{thebibliography}

\appendices
\section{What Was Decided When}
\label{app:when}
All dates are December 2026.
\begin{itemize}
\item \textbf{25th and early 26th: pilots.} The familiar view with the right answer given (Table~\ref{tab:pilot}) and the fixed shift rule (Fig.~\ref{fig:shift}). A first comparison of reasoning recipes on 69 questions favored ours.
\item \textbf{26th, from 02:00: first test of reasoning recipes,} 98 new questions, with a rule fixed before the run: at least 15 points above the better simple prompt where knowledge is needed, and at most 10 points below it elsewhere. Not passed.
\item \textbf{26th, until 06:58: practice and second test.} Four more recipes were tried on 51 practice questions, and the best one was tested once on 100 unused questions. Not passed. Six of these questions lacked a tracker note because of an error of ours. Without them the result is the same (56\% against 85\% on the other changes).
\item \textbf{26th, 08:50: main experiment fixed.} We had planned to compare reasoning recipes on the robot, but only if one passed. Since none did, we changed the question to ``same thought, different ways to act'' and wrote down the rivals and the success rule. No robot run on the 111 cases had been made before.
\item \textbf{26th, 09:00--12:01: main experiment,} run once. The split into one and two broken pieces and the analysis of lifted and placed objects (Fig.~\ref{fig:why}) were made afterwards.
\end{itemize}

\section{All Numbers of the Main Experiment}
\begin{table}[h]
\centering\footnotesize
\caption{Successful cases. ``Limit'': correct thought given.}
\label{tab:all}
\setlength{\tabcolsep}{3.2pt}
\begin{tabular}{@{}lrrrrrr@{}}
\toprule
Change & cases & none & \say{} & \goto{} & \textbf{ours} & limit\\
\midrule
Basket moved & 29 & 1 & 1 & 19 & \textbf{26} & 26\\
Target moved + blocked & 24 & 0 & 0 & 3 & \textbf{19} & 19\\
Target missing & 29 & 0 & 0 & 2 & \textbf{16} & 21\\
Missing + basket moved & 29 & 0 & 0 & 0 & \textbf{15} & 24\\
\midrule
All & 111 & 1 & 1 & 24 & \textbf{76} & 90\\
\bottomrule
\end{tabular}
\end{table}
\begin{table}[h]
\centering\footnotesize
\caption{Pilot with the right answer given, 10 cases per row, changes present from the start (basket: after the grasp). Unseen objects did not pass our pilot rule, because the policy already handled them well.}
\label{tab:pilot}
\begin{tabular}{@{}lrrr@{}}
\toprule
Change & no reasoning & new words & familiar view\\
\midrule
Basket moved & 0\% & -- & \textbf{100\%}\\
Target missing & 0\% & 20\% & \textbf{70\%}\\
Object never seen before & 70\% & 80\% & 90\%\\
\bottomrule
\end{tabular}
\end{table}

\begin{table}[h]
\centering\footnotesize
\caption{Tests of the reasoning model. ``Knowledge'': missing target, missing target and moved basket, or an object never grasped. Percent fully right; in the last column, valid replacements.}
\label{tab:exam}
\setlength{\tabcolsep}{4pt}
\begin{tabular}{@{}lrrr@{}}
\toprule
Prompt & knowledge & other & replacement\\
\midrule
\textit{First test} & (58) & (40) & (42)\\
Think step by step & 5 & 85 & 1/42\\
+ replacement hint & 45 & 78 & 28/42\\
Piece by piece (used on the robot) & 45 & 88 & 33/42\\
Piece by piece, short lines & 47 & 42 & 30/42\\
\quad without the purpose question & 14 & 50 & 12/42\\
\quad without looking again & 43 & 48 & 27/42\\
\midrule
\textit{Second test} & (60) & (40) & (44)\\
Think step by step & 3 & 80 & 0/44\\
+ replacement hint & 40 & 72 & 27/44\\
Piece by piece, with an example & 62 & 50 & 29/44\\
\bottomrule
\end{tabular}
\end{table}

\section{The Reasoning Prompt}
The model receives two pictures with numbered objects, the plan in four pieces, the tracker notes, and the list of objects it has often grasped. On the robot we used this recipe, which had found the most replacements in the first test:
\begin{quote}\small\itshape
1. Go through the plan piece by piece: WHAT, FROM, HOW, TO. For each piece compare picture 1 with picture 2 and say `still works' or `broken'. 2. For each broken piece only: what was this piece for? Replace it by the most familiar thing that does the same job. Leave all other pieces as they are. 3. Look at picture 2 again with the repaired plan: would it work now? If not, repair again.
\end{quote}

\section{Details for Reproduction}
\label{app:details}
\begin{itemize}
\item \textbf{Policy.} GR00T N1.7, LIBERO-Object checkpoint; 256-pixel external and wrist cameras; a new query every 8 control steps; at most 450 steps per episode; one fixed random seed.
\item \textbf{Reasoning.} Qwen3-VL-4B-Instruct, greedy decoding, at most 700 new tokens. If no readable answer was found, only the final JSON was requested.
\item \textbf{Hardware.} One laptop with an NVIDIA RTX 4080 Laptop GPU (12\,GB). The two models ran one after the other. The main experiment took three hours.
\item \textbf{Changes.} Basket: 15 to 26\,cm. Target: 10 to 28\,cm, with a tall object directly beside it. New positions were drawn at random and kept if a scripted hand could solve the case. Initial states 20 to 27 of each task.
\item \textbf{Replacements.} Butter and cream cheese; ketchup and BBQ sauce; milk and orange juice.
\item \textbf{Familiar view.} All objects are placed at their original poses, the target relative to the hand by Eq.~(1), and the arm is posed by inverse kinematics; both cameras are then rendered. In 25 policy queries of the whole experiment the arm pose was off by more than 0.02 (position and angle error combined).
\item \textbf{Identical runs.} If two ways of acting led to exactly the same behavior in a case, it was run once and counted for both.
\item \textbf{Success.} The object lies within 9\,cm of the basket center and below its rim, and the gripper is open and away from it.
\end{itemize}
\end{document}